\documentclass[10pt,twocolumn,letterpaper]{article}

\usepackage{cvpr}

\usepackage[T1]{fontenc}

\usepackage{tabularx}
\usepackage{multirow}
\usepackage{booktabs}
\usepackage{graphicx}
\usepackage{amssymb}
\usepackage{cuted}
\usepackage{caption}

\definecolor{cvprblue}{rgb}{0.21,0.49,0.74}
\usepackage[pagebackref,breaklinks,colorlinks,allcolors=cvprblue]{hyperref}

\def\confName{CVPR}
\def\confYear{2027}

\title{VLMat: VLM-Guided Multi-View Material Estimation
for Complex Scenes}

\author{
  Hongyi Gao$^{1}$ \quad
  Cong Wang$^{1}$ \quad
  Gang Xu$^{1}$ \quad
  Qi Wang$^{2}$ \\
  Zheng Dong$^{3}$ \quad
  James Tompkin$^{4}$ \quad
  Weiwei Xu$^{5}$ \quad
  Jiamin Xu$^{1}$ \\[4pt]
  $^{1}$Hangzhou Dianzi University \qquad
  $^{2}$North China Electric Power University \\
  $^{3}$Zhejiang Sci-Tech University \qquad
  $^{4}$Brown University \qquad
  $^{5}$Zhejiang University
}

\begin{document}

\maketitle

\begin{strip}
    \centering
    \includegraphics[width=\textwidth,trim=0 22 0 14,clip]{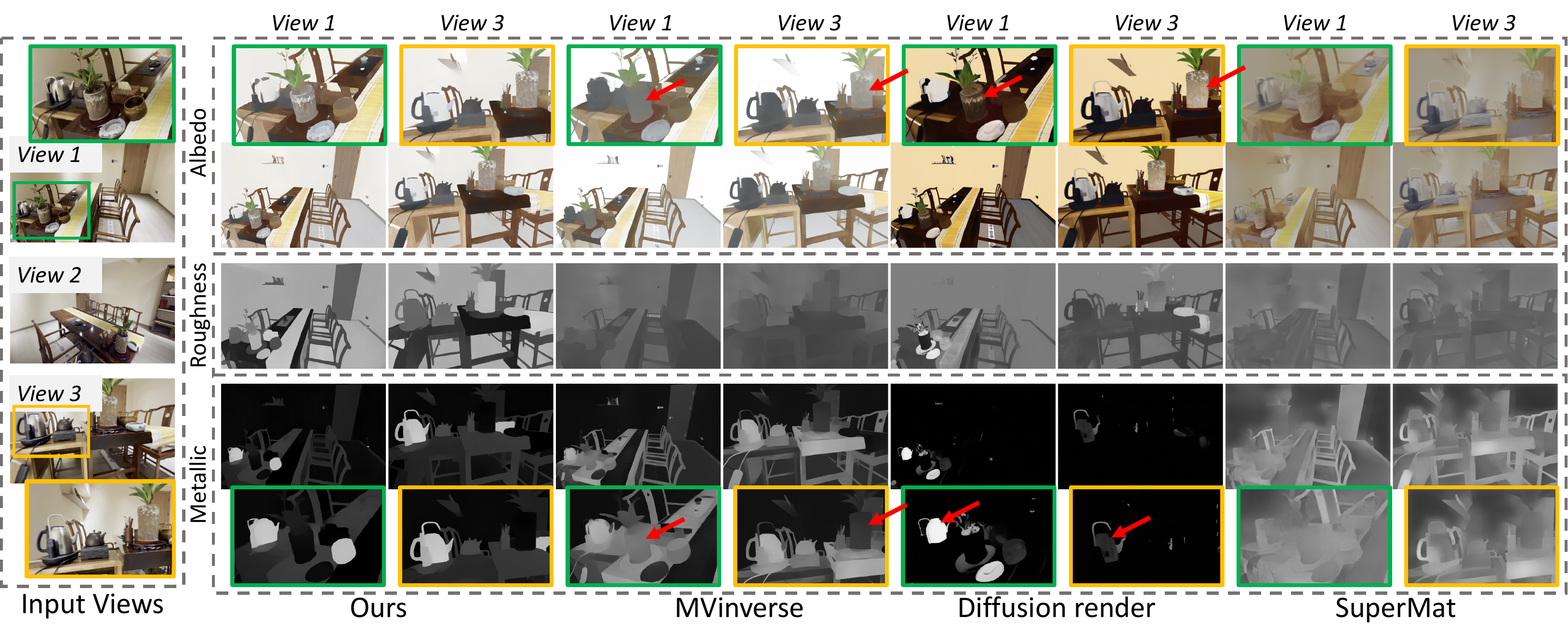}
    \captionsetup{hypcap=false,aboveskip=6pt}
    \captionsetup{hypcap=false}
    \captionof{figure}{\textbf{Multi-view material estimation from \emph{real-captured} RGB inputs.} Given three RGB images of a scene from DL3DV~\cite{ling2024dl3dv}, we compare the predicted albedo, roughness, and metallicity of our method, MVInverse~\cite{wu2025mvinverse}, DiffusionRenderer~\cite{liang2025diffusionrenderer}, and SuperMat~\cite{hong2025supermat}. Our method better distinguishes surfaces with different roughness and metallicity and produces more consistent material estimates across views. The green and yellow boxes show close-ups from two viewpoints. Red arrows highlight cross-view changes in the predicted albedo and metallicity of the plant pot in MVInverse and in the predicted metallicity of the metal kettle in DiffusionRenderer.}
    \captionsetup{hypcap=true}
    \label{fig:teaser}
\end{strip}

\begin{abstract}
Material estimation from images is ambiguous: roughness and metallicity are hard to judge where reflections are weak. Inspired by how humans recognize what a surface is made of and move their heads to see its reflections shift, we combine both cues in a feed-forward network for sparse multi-view material estimation. A vision-language model (VLM) assigns each object roughness and metallicity classes, which the network refines into continuous per-pixel estimates through area-weighted cross-attention. Then, a frozen geometry model supplies cross-view correspondence to a trainable material branch, keeping predictions consistent across views. As scene datasets lack roughness and metallicity labels, we re-render them with object-level materials under varied lighting. On synthetic benchmarks, we {more than halve} roughness and metallicity error against the best prior method and {reduce it by a third} against methods retrained on our data, with better cross-view consistency.
\end{abstract}

\section{Introduction}
\label{sec:intro}

Material estimation recovers the albedo, roughness, and metallicity of surfaces from images, enabling relighting and material editing. The problem is ambiguous: a smooth surface reflecting dim surroundings can look rough, and a metal reflecting a colored scene can look like a colored dielectric. From a single view, many combinations of material and illumination explain the observations equally well. Learning-based methods reduce this ambiguity by learning how materials appear across large training sets~\cite{zeng2024rgbx,liang2025diffusionrenderer,wu2025mvinverse}, yet they still struggle to distinguish levels of roughness and metallicity, especially where reflections are weak or absent~\cite{kocsis2024intrinsic,wu2025mvinverse} (Fig.~\ref{fig:teaser}). Two further sources of evidence can help: recognizing the kind of material a surface is made of, and observing it from a few viewpoints.

Recognizing the kind of material a surface is made of constrains its reflectance. Humans expect a kettle to be polished metal and a sofa to be rough fabric, and estimates of surface properties such as gloss are closely tied to the recognition of material classes~\cite{fleming2017material}. Such expectations do not settle the answer---metal may be polished or brushed, and wood varnished or bare---but they narrow the options, leaving appearance to decide among them. Computer vision has long tried to exploit this link between recognizing a material and estimating its reflectance~\cite{dror2001recognition,bell2015minc,schwartz2020recognizing}, but recognition was unreliable and tied to fixed taxonomies (Sec.~\ref{sec:related}). Vision-language models (VLMs) may lower this barrier: without task-specific training, they can grade the likely roughness and metallicity of a surface, drawing on what it is, how it looks, and the scene around it~\cite{fang2024makeitreal,wei2025pbr3dgenvlmguidedmeshgeneration,dirik2026reasonx}. Such grades are too coarse and error-prone to use as answers. Our hypothesis is that they are still useful as guidance: a weak, object-level signal that a network trained on physically rendered data can refine within each object and override where the image evidence disagrees.

Observing a surface from a few viewpoints, such as a human moving their head to judge a material, lets reflections slide across a surface as the viewpoint changes. This motion both strengthens perceived gloss~\cite{sakano2010head} and helps to tell shiny from matte~\cite{doerschner2011motion}. As a material is fixed across views while highlights move, comparing views can separate the two, provided the views can be put in correspondence. Per-scene optimization methods obtain it by fitting a 3D representation to the images of each scene~\cite{zhang2021nerfactor,jin2023tensoir,liang2024gsir,sun2025svgir,niu2026sgsintrinsic}. Geometric foundation models such as VGGT~\cite{wang2025vggt} and Pi3~\cite{wang2025pi3} now recover this correspondence from sparse images, and recent multi-view methods adapt them to material and intrinsic estimation~\cite{wu2025mvinverse,du2026mvid}. However, such adaptation requires fine-tuning under material supervision, which risks weakening the geometric representations that cross-view consistency depends on.

Neither source suffices alone: VLM grades are coarse, and existing multi-view methods still confuse levels of roughness and metallicity~\cite{wu2025mvinverse}. Thus, we combine both in a feed-forward network for sparse multi-view material estimation. For each segmented object in each view, a VLM~\cite{bai2023qwenvl} assigns a coarse grade of roughness (low, medium, or high) and of metallicity (low or high), or declines to judge; the network takes these grades as classes for conditioning through area-weighted cross-attention. A frozen Pi3 geometry branch injects its features into a trainable material branch at multiple depths, supplying cross-view correspondence without being altered by material training. As existing scene datasets lack roughness and metallicity labels~\cite{roberts2021hypersim,zheng2020structured3d}, we re-render their views with randomly assigned object-level materials under varied lighting to complete supervision. Given multi-view images and the per-object classes, our network predicts albedo, roughness, metallicity, and surface normals in a single forward pass.

Our main contributions are:
\begin{itemize}
    \item A formulation of material estimation as conditional regression on per-object VLM reflectance classes, with area-weighted multi-scale cross-attention that aligns the classes with object boundaries inside each visual patch.

    \item A dual-branch architecture that conditions a trainable material network on features from a frozen geometric foundation model, preserving the cross-view correspondence needed for consistent estimation across sparse views.

    \item A multi-view re-rendering pipeline that produces training views with complete roughness and metallicity annotations, fixed material assignments across viewpoints, and varied illumination.
\end{itemize}

On synthetic benchmarks with sparse multi-view input, our method {more than halves roughness and metallicity error} over the best prior method, and {reduces it by a third} over prior methods retrained on our data. Adding VLM guidance to the same network {reduces both errors by about a quarter}, consistent with our hypothesis that coarse per-object classes are useful guidance. Our method also {improves cross-view consistency} and {the relighting of real scenes}.

\section{Related Work}
\label{sec:related}

\begin{figure*}[t]
    \centering
    \includegraphics[width=\textwidth]{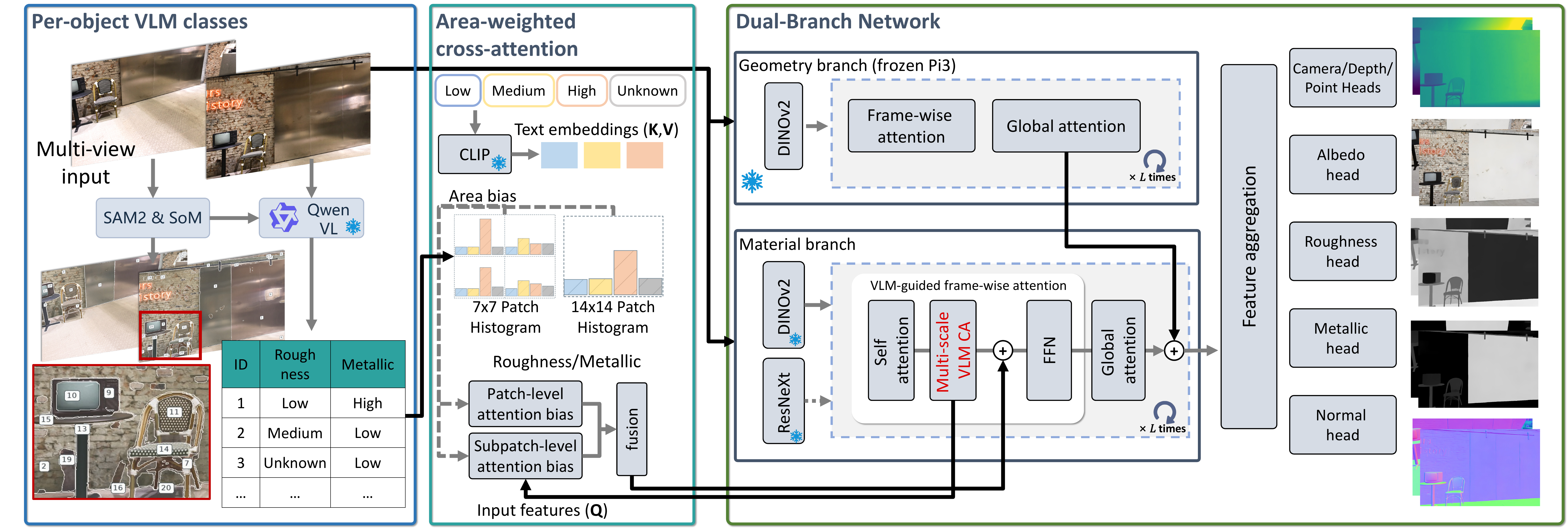}
    \caption{\textbf{Overview.} Given multi-view images, we segment objects with SAM2, mark them using Set-of-Mark (SoM), and prompt Qwen-VL to assign roughness and metallicity classes. We encode the classes with CLIP and fuse the resulting embeddings with visual features through multi-scale cross-attention, using the area fraction of each class within each patch and subpatch as an attention bias. To improve the cross-view consistency of material predictions, we inject geometric features from a frozen Pi3~\cite{wang2025pi3} branch into the trainable material branch. The network predicts albedo, roughness, metallicity, and surface normals, along with camera parameters, depth, and 3D points.}
    \label{fig:pipeline}
\end{figure*}

\vspace{-2pt}
\noindent\textbf{Learning-based Material Estimation.}
Recent learning-based methods exploit generative priors for material estimation and intrinsic decomposition. Intrinsic Image Diffusion~\cite{kocsis2024intrinsic} and RGB$\leftrightarrow$X~\cite{zeng2024rgbx} adapt pretrained diffusion models to estimate material and other intrinsic properties, and IntrinsicAnything~\cite{chen2024intrinsicanything} and MaterialFusion~\cite{litman2025materialfusion} incorporate learned material priors into optimization-based inverse rendering under unknown illumination. DiffusionRenderer~\cite{liang2025diffusionrenderer} uses video diffusion models for inverse and forward rendering, and RGBX-Next~\cite{zeng2026rgbxnext} extends generative rendering to images, videos, and streams. Ouroboros~\cite{sun2025ouroboros} and SuperMat~\cite{hong2025supermat} adapt diffusion models for single-step prediction, using cycle consistency and re-rendering losses respectively, while DNF-Intrinsic~\cite{zheng2025dnfintrinsic} learns a deterministic image-to-intrinsic mapping with flow matching.

\vspace{4pt}\noindent\textbf{Multi-View and Geometry-Aware Estimation.}
Multi-view methods exploit information across observations to improve estimation accuracy and consistency. IDArb~\cite{li2025idarb} performs diffusion-based intrinsic decomposition with varying numbers of views and illumination conditions, MatMart~\cite{wu2026matmart} combines material prediction from observed views with material generation for unobserved regions of 3D objects, and MAIR++~\cite{choi2025mairpp} estimates materials and lighting through multi-view feature aggregation. Geometric foundation models such as VGGT~\cite{wang2025vggt} and Pi3~\cite{wang2025pi3} recover depth, camera poses, and cross-view correspondence from sparse images, and MVInverse~\cite{wu2025mvinverse} and MVID~\cite{du2026mvid} fine-tune such backbones for material estimation and intrinsic decomposition, respectively, which may weaken the features that encode cross-view correspondence. In contrast, we keep a Pi3 backbone frozen and transfer its features to a separate material branch through zero-initialized injection~\cite{zhang2023controlnet} and geometry distillation.

\vspace{4pt}\noindent\textbf{Material Recognition and Reflectance.}
Recognizing materials and estimating their reflectance have long been linked. Early systems classified surfaces as metal, plastic, or paper from image statistics under unknown illumination~\cite{dror2001recognition}, but material recognition from local appearance remained unreliable~\cite{liu2010exploring}. Later work showed that context helps: OpenSurfaces annotates surfaces with both reflectance and the object they belong to~\cite{bell2013opensurfaces}, and material recognition improves when objects and scenes are taken into account~\cite{bell2015minc,schwartz2016context}. Material properties such as glossiness can also be recognized as visual attributes~\cite{cimpoi2014describing,schwartz2020recognizing}. Recognized materials have been used to assign reflectance, for example by classifying materials in photographs and transferring SVBRDFs to 3D shapes~\cite{park2018photoshape}. These approaches depend on fixed taxonomies and dedicated training data, and have not guided dense reflectance estimation in scenes.

\vspace{4pt}\noindent\textbf{VLM-Guided Material Estimation.}
VLMs recognize objects from an open vocabulary and offer a new route to this kind of guidance. ReasonX~\cite{dirik2026reasonx} uses relative intrinsic-property judgments from a VLM as rewards for fine-tuning intrinsic predictors. Make-it-Real~\cite{fang2024makeitreal} uses VLM-based material recognition and matching to guide material assignment for 3D objects. PBR3DGen~\cite{wei2025pbr3dgenvlmguidedmeshgeneration} incorporates component-level judgments about metallic and reflective properties into multi-view diffusion-based PBR estimation for 3D asset generation. Our work instead conditions feed-forward multi-view scene material estimation on per-object roughness and metallicity classes.

\vspace{4pt}\noindent\textbf{Material Supervision.}
Learning-based material estimation depends on training data with aligned images and material annotations. Datasets such as Hypersim~\cite{roberts2021hypersim} and Structured3D~\cite{zheng2020structured3d} provide photorealistic scene observations and geometric or intrinsic annotations, but their released image annotations lack explicit roughness and metallicity maps. As MVInverse~\cite{wu2025mvinverse} notes, roughness and metallicity labels are much sparser than albedo labels and exist in only a few datasets, which limits the supervision available for learning these properties across diverse scenes. We construct additional training pairs by assigning object-level materials and physically re-rendering scene geometry reconstructed from available depth maps. Material assignments remain fixed across viewpoints and lighting conditions, providing complete roughness and metallicity supervision with cross-view consistency and varied appearance.

\section{Method}
\label{sec:method}

\subsection{Overview}
\label{sec:overview}

Our network estimates materials from sparse views by combining the two recognition and viewpoint cues of \cref{sec:intro} (Fig.~\ref{fig:pipeline}), to reduce material ambiguity and cross-view inconsistency. For recognition, a VLM assigns each segmented object roughness and metallicity classes (Sec.~\ref{sec:material_reasoning}), which condition the visual features through area-weighted cross-attention at patch and subpatch scales (Sec.~\ref{sec:multiscale_attention}). For multiple views, a dual-branch design injects features from a frozen Pi3 branch into a trainable material branch at multiple depths, supplying cross-view correspondence (Sec.~\ref{sec:dual_branch}). Given multi-view images and the per-object classes, the network predicts albedo, roughness, metallicity, and surface normals in a single forward pass. We train on existing scene datasets re-rendered with complete roughness and metallicity annotations (Sec.~\ref{sec:material_completion}), using three objectives (Sec.~\ref{sec:training}).


\subsection{Cross-View Consistent Dual-Branch Network}
\label{sec:dual_branch}

Comparing views can separate a fixed material from moving reflections only if the views are in correspondence. Fine-tuning a geometric foundation model under material supervision risks weakening the cross-view attention that carries this correspondence, and with it the consistency of predictions. Thus, we use a dual-branch network: a frozen Pi3~\cite{wang2025pi3} geometry branch and a trainable material branch.
%
The frozen branch retains pretrained geometric representations and attention-based cross-view correspondences, while the material branch learns material-specific representations with guidance from the frozen branch.

The material branch alternates between frame-wise attention for within-view processing and global attention for cross-view interaction. We introduce VLM guidance only within frame-wise attention blocks, retaining the original global attention mechanism. To guide cross-view aggregation, intermediate features from the frozen geometry branch are injected at selected global attention blocks:
\begin{equation}
\mathbf{H}_{l+1}
=
\mathcal{B}_l(\mathbf{H}_l)
+
\mathcal{Z}_l(\mathbf{G}_l),
\label{eq:geometry_fusion}
\end{equation}
where $\mathbf{H}_l$ denotes the material features entering block $l$, $\mathbf{G}_l$ denotes the corresponding geometric features, $\mathcal{B}_l$ is the material transformer block, and $\mathcal{Z}_l$ is a learnable projection. Following ControlNet~\cite{zhang2023controlnet}, the projections are initialized to zero, allowing geometric guidance to be introduced without perturbing the initial material representations.

This hierarchical injection supplies geometric information at multiple network depths. We further encourage the material branch to retain geometric awareness through auxiliary geometry prediction and distillation from the frozen branch, as detailed in Sec.~\ref{sec:training}.

\subsection{Per-Object VLM Classes}
\label{sec:material_reasoning}

Roughness and metallicity are hard to infer from appearance alone because their visual effect depends on illumination and viewpoint; where reflections are weak, the image does not determine them. Thus, we ask a VLM to grade each object, drawing on what it is, how it looks, and the scene around it.


For each input view, we apply SAM2~\cite{ravi2025sam2} to obtain segments, each of which we treat as an object although it may cover only part of one. We mark them with visual identifiers following Set-of-Mark prompting~\cite{yang2023setofmark}. Then, Qwen-VL~\cite{bai2023qwenvl} assigns each object a roughness class of \emph{low}, \emph{medium}, or \emph{high} and a metallicity class of \emph{low} or \emph{high}. The VLM may also answer \emph{unknown} for either property when it cannot judge reliably, so it is not forced to guess. To facilitate these judgments, the prompt includes a composite thumbnail containing six reference renderings with different roughness and metallicity combinations.

The classes are encoded by a frozen CLIP text encoder~\cite{radford2021clip}. They act as guidance: the network refines them into continuous per-pixel estimates and does not treat them as answers. We give class intervals, reference material values, and the complete prompt in supplementary material.

\subsection{Area-Weighted Cross-Attention}
\label{sec:multiscale_attention}

We incorporate the class text embeddings into the per-view visual features through cross-attention at patch and subpatch scales. As a patch may contain several segments, the attention weights each class by the fraction of the patch's area it occupies, guiding roughness and metallicity estimation without adding visual tokens.

\noindent\textbf{Patch and subpatch cross-attention.}
Visual features serve as queries, while material text embeddings provide keys and values. We perform cross-attention separately for roughness and metallicity, treating \emph{unknown} classes as missing guidance; the attribute index is omitted below for clarity.

Let $\mathbf{X}\in\mathbb{R}^{N\times d_v}$ contain the features of $N$ visual patches, each covering $14\times14$ pixels, and let $\mathbf{T}\in\mathbb{R}^{C\times d_t}$ contain the embeddings of the $C$ classes. We compute
\begin{equation}
\mathbf{Q}=\mathbf{X}\mathbf{W}_Q,\qquad
\mathbf{K}=\mathbf{T}\mathbf{W}_K,\qquad
\mathbf{V}=\mathbf{T}\mathbf{W}_V,
\label{eq:text_qkv}
\end{equation}
where the learnable projections map queries and keys to dimension $d_k$ and values to dimension $d_h$. A bold matrix symbol indexed by $i$ denotes its $i$-th row; thus, $\mathbf{Q}_i=\mathbf{Q}_{i,:}=\mathbf{X}_i\mathbf{W}_Q$ is the query for patch $i$.

To associate each patch with the classes it contains, we use the segmentation masks and VLM labels to compute the fraction of the patch covered by each class. Let $\rho_{i,c}^{(14)}$ denote the area labeled as class $c$ within patch $i$, divided by the total area of the patch. We exclude regions labeled \texttt{unknown} from the class fractions and apply no normalization. The area bias and patch-level attention output are:
\begin{equation}
\begin{aligned}
B_{i,c}^{(14)}
&=\log\!\left(\rho_{i,c}^{(14)}+\epsilon\right),\\
\mathbf{O}_i^{(14)}
&=
\operatorname{softmax}\!\left(
\frac{\mathbf{Q}_i\mathbf{K}^{\top}}{\sqrt{d_k}}
+\mathbf{B}_i^{(14)}
\right)\mathbf{V},
\end{aligned}
\label{eq:patch_text_attention}
\end{equation}
where $\epsilon=0.018$ is a small smoothing constant, $\mathbf{B}_i^{(14)}$ collects the class-wise biases, and softmax is applied over classes. This logarithmic bias weights the unnormalized attention scores by the smoothed area fractions, combining visual--textual compatibility with spatial material composition.

A single $14\times14$ patch may contain multiple segments, making patch-level area fractions insufficient to describe localized variations. We therefore divide each patch into four non-overlapping $7\times7$ subpatches. Since the backbone provides only one visual feature per parent patch, we replicate its query and compute cross-attention independently using each subpatch's area fraction:
\begin{equation}
\begin{aligned}
\mathbf{Q}_{i,j}^{(7)}
&=\mathbf{Q}_i,~~
B_{i,j,c}^{(7)}
=\log\!\left(\rho_{i,j,c}^{(7)}+\epsilon\right),\\
\mathbf{O}_{i,j}^{(7)}
&=
\operatorname{softmax}\!\left(
\frac{\mathbf{Q}_{i,j}^{(7)}\mathbf{K}^{\top}}{\sqrt{d_k}}
+\mathbf{B}_{i,j}^{(7)}
\right)\mathbf{V},
\end{aligned}
\label{eq:subpatch_text_attention}
\end{equation}
for $j\in\{1,2,3,4\}$, where $\rho_{i,j,c}^{(7)}$ is the area fraction of class $c$ within subpatch $j$. Although the queries are shared, subpatch-specific biases produce independently normalized attention distributions, providing finer spatial guidance without introducing additional visual tokens.

\noindent\textbf{Multi-scale fusion.}
We project the patch-level output and the ordered concatenation
of the four subpatch outputs into the visual feature space,
and sum the two contributions:
\begin{equation}
\begin{aligned}
\Delta\mathbf{X}_i^{a}
={}&
\mathbf{O}_i^{(14),a}\mathbf{W}_{14}^{a}+
\left[
\mathbf{O}_{i,1}^{(7),a},
\ldots,
\mathbf{O}_{i,4}^{(7),a}
\right]\mathbf{W}_{7}^{a},
\end{aligned}
\label{eq:dual_scale}
\end{equation}
where $a\in\{r,m\}$ denotes roughness or metallicity, and
$[\cdot,\ldots,\cdot]$ denotes concatenation along the feature
dimension. Thus, concatenating four $d_h$-dimensional subpatch
outputs produces a $4d_h$-dimensional feature.
The projections are
$\mathbf{W}_{14}^{a}\in\mathbb{R}^{d_h\times d_v}$ and
$\mathbf{W}_{7}^{a}\in\mathbb{R}^{4d_h\times d_v}$.

The roughness and metallicity updates are concatenated along
the feature dimension and projected through a residual update:
\begin{equation}
\tilde{\mathbf{X}}_i
=
\mathbf{X}_i+
\left[
\Delta\mathbf{X}_i^{r},
\Delta\mathbf{X}_i^{m}
\right]\mathbf{W}_O,
\label{eq:material_feature_update}
\end{equation}
where $r$ and $m$ indicate the two attributes,  $\mathbf{W}_O\in\mathbb{R}^{2d_v\times d_v}$ is a learnable output projection. The updated features retain one token per $14\times14$ patch while incorporating material guidance from both scales.

\subsection{Re-rendered Training Data}
\label{sec:material_completion}

Accurate roughness and metallicity estimation requires diverse, spatially aligned material supervision. For datasets that lack roughness or metallicity annotations, including Hypersim~\cite{roberts2021hypersim} and Structured3D~\cite{zheng2020structured3d}, we randomly assign the missing properties at the object level and re-render the original camera views. We use the fully annotated data from InteriorVerse~\cite{InteriorVerse} directly. To broaden scene diversity, we arrange objects from ABO~\cite{ABO} into new scenes and render them. We also generate the City and Forest subsets by rendering urban and forest environments, respectively, from Epic Games' City Sample project for Unreal Engine~\cite{epic2026citysample}. For datasets with predefined splits, we follow the original training and test splits. CGIntrinsics~\cite{li2018cgintrinsics} and PRID~\cite{PRID} also provide albedo supervision during training. After filtering out low-quality images, the final collection comprises $296{,}896$ images from Hypersim ($65{,}906$), Structured3D ($58{,}056$), ABO ($83{,}785$), InteriorVerse ($24{,}420$), City ($21{,}161$), Forest ($6{,}856$), CGIntrinsics ($19{,}167$), and PRID ($17{,}545$).

\begin{figure}[t]
    \centering
    \includegraphics[width=0.95\linewidth]{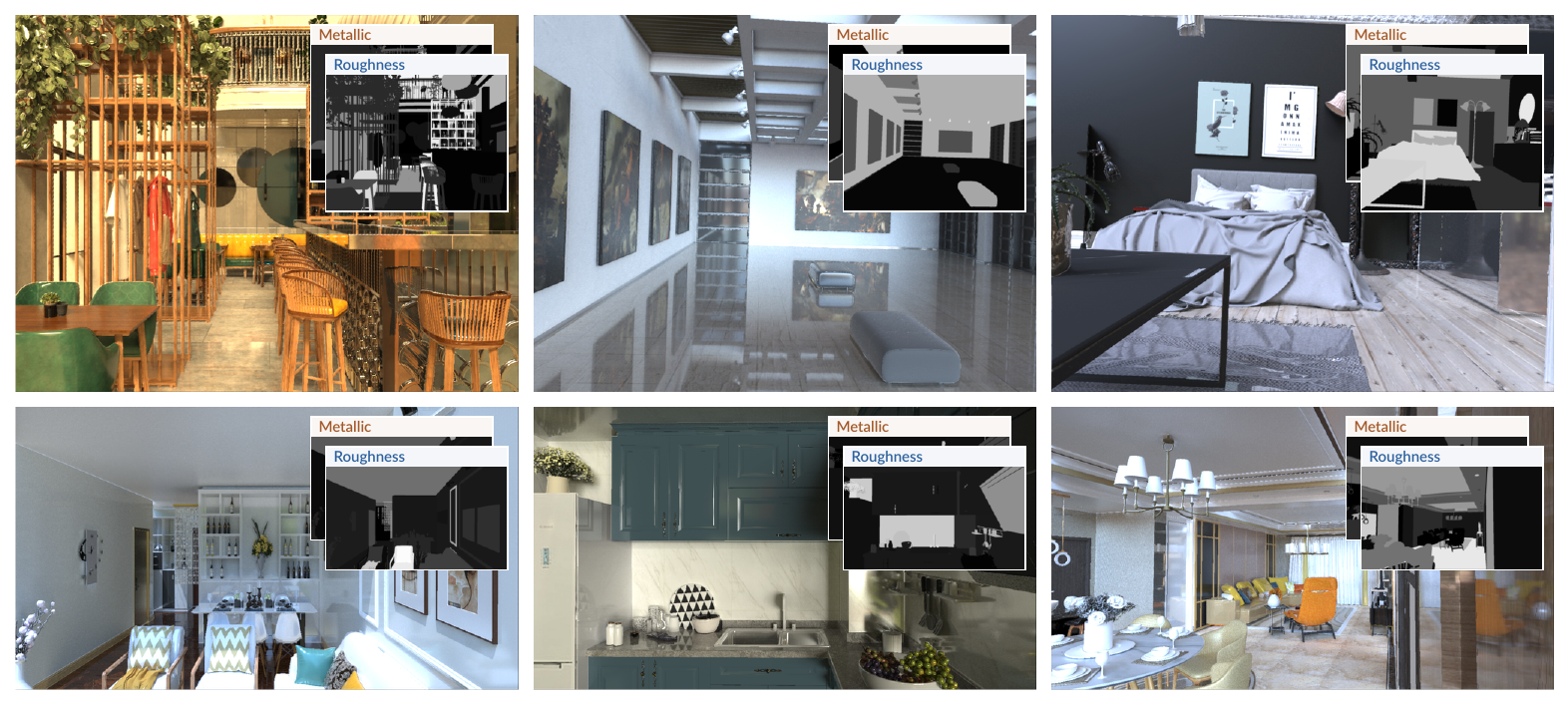}
    \caption{
\textbf{Examples from our re-rendered dataset.} Views are re-rendered from Hypersim (top) and Structured3D (bottom) scenes, with the upper-right insets showing the randomly assigned per-object roughness and metallicity values used for rendering.
    }
    \label{fig:synthetic_data}
\end{figure}

\begin{table*}[t]
\centering
\caption{Quantitative comparison on synthetic and real-world test sets.}
\label{tab:synthetic_real_comparison}
\setlength{\tabcolsep}{5pt}
\renewcommand{\arraystretch}{1.12}
\resizebox{\textwidth}{!}{%
\begin{tabular}{lccccc@{\hspace{14pt}}ccccc@{\hspace{14pt}}c}
\toprule
\multicolumn{1}{c}{\multirow{3}{*}[1.5pt]{Method}}
& \multicolumn{5}{c@{\hspace{14pt}}}{\shortstack[c]{\strut Hypersim / Structured3D / InteriorVerse\\\strut test sets (single view)}}
& \multicolumn{5}{@{}c@{\hspace{14pt}}}{\shortstack[c]{\strut Hypersim / Structured3D / InteriorVerse\\\strut test sets (multi-view)}}
& \shortstack[c]{\strut MIT\\\strut test sets} \\
\cmidrule(l{5pt}r{14pt}){2-6}
\cmidrule(l{0pt}r{14pt}){7-11}
\cmidrule(l{0pt}r{5pt}){12-12}
& \multicolumn{3}{c}{Albedo} & Roughness & Metallic
& \multicolumn{3}{@{}c}{Albedo} & Roughness & Metallic
& Relighting \\
\cmidrule(lr){2-4}\cmidrule(lr){5-5}\cmidrule(l{5pt}r{14pt}){6-6}
\cmidrule(l{0pt}r{5pt}){7-9}\cmidrule(lr){10-10}\cmidrule(l{5pt}r{14pt}){11-11}\cmidrule(l{0pt}r{5pt}){12-12}
& PSNR $\uparrow$ & SSIM $\uparrow$ & LPIPS $\downarrow$ & RMSE $\downarrow$ & RMSE $\downarrow$
& PSNR $\uparrow$ & SSIM $\uparrow$ & LPIPS $\downarrow$ & RMSE $\downarrow$ & RMSE $\downarrow$ & PSNR $\uparrow$ \\
\midrule

RGB$\leftrightarrow$X~\cite{zeng2024rgbx}
& 16.20 & 0.7458 & 0.3010 & 0.3336 & 0.4213
& N/A & N/A & N/A & N/A & N/A
& 15.24 \\

Intrinsic Image Diffusion~\cite{kocsis2024intrinsic}
& 14.81 & 0.7213 & 0.3652 & 0.2767 & 0.2603
& N/A & N/A & N/A & N/A & N/A
& 14.22 \\

IDArb~\cite{li2025idarb}
& 13.69 & 0.7024 & 0.4144 & 0.3057 & 0.4840
& 13.77 & 0.6946 & 0.4357 & 0.3022 & 0.4515
& 14.22 \\

DiffusionRenderer~\cite{liang2025diffusionrenderer}
& 13.36 & 0.6948 & 0.3708 & 0.2972 & 0.2896
& 13.90 & 0.6943 & 0.3631 & 0.2974 & 0.2791
& 16.78 \\

SuperMat~\cite{hong2025supermat}
& 13.77 & 0.7275 & 0.4053 & 0.2810 & 0.3750
& 13.49 & 0.7053 & 0.4477 & 0.3000 & 0.4585
& 15.68 \\

Ouroboros~\cite{sun2025ouroboros}
& 13.14 & 0.6788 & 0.3431 & 0.2182 & 0.2336
& 13.20 & 0.6698 & 0.3639 & 0.2291 & 0.2446
& 15.43 \\

MAIR++~\cite{choi2025mairpp}
& 14.73 & 0.7389 & 0.4282 & 0.6168 & N/A
& 13.35 & 0.7003 & 0.5351 & 0.4468 & N/A
& N/A \\

MVInverse~\cite{wu2025mvinverse}
& 17.67 & 0.7815 & 0.2748 & 0.2298 & 0.2203
& 18.16 & 0.7761 & 0.2757 & 0.2298 & 0.2223
& 16.64 \\

\midrule

MVInverse (our dataset)
& 18.63 & 0.8222 & 0.2270 & 0.1690 & 0.1613
& 19.04 & 0.8171 & 0.2279 & 0.1574 & 0.1545
& 17.41 \\

IDArb (our dataset)
& 16.85 & 0.7632 & 0.2417 & 0.2141 & 0.1899
& 17.27 & 0.7586 & 0.2379 & 0.2045 & 0.1808
& 16.56 \\

MAIR++ (our dataset)
&16.73 & 0.7460 & 0.3785 & 0.2711 & N/A
& 16.01 & 0.7150 & 0.4032 & 0.2662 & N/A
& N/A \\

\midrule

\textbf{Ours}
& \textbf{21.41} & \textbf{0.8373} & \textbf{0.2013} & \textbf{0.1187} & \textbf{0.1174}
& \textbf{21.41} & \textbf{0.8311} & \textbf{0.2036} & \textbf{0.1037} & \textbf{0.1042}
& \textbf{17.92} \\

\bottomrule
\end{tabular}%
}
\end{table*}

We apply the same pipeline to all re-rendered data. For each target view, we triangulate the depth maps of the target frame and its two immediate temporal neighbors, then transform the resulting meshes into the target camera coordinate system. The neighboring views recover surfaces that are invisible in the target view but can contribute to shadows and reflections. After refining the geometry, we identify objects using instance annotations and available geometric or semantic identifiers. We randomly assign roughness and metallicity at the object level, retain the original albedo as the BSDF base color, and keep each object's material properties fixed across viewpoints and lighting conditions. We re-render the original camera views with Mitsuba~3~\cite{jakob2022mitsuba3}, sampling two lighting conditions per scene from a pool of $1{,}923$ HDR environment maps and applying each condition consistently across all viewpoints. Figure~\ref{fig:synthetic_data} shows representative renders and their corresponding roughness and metallicity maps. The supplementary material details the rendering settings and data composition.

\subsection{Losses}
\label{sec:training}

Our training objective combines material prediction, geometry distillation, and cross-view warping losses,
\begin{equation}
\mathcal{L}
=
\mathcal{L}_{mat}
+\lambda_{geo}\mathcal{L}_{geo}
+\lambda_{cv}\mathcal{L}_{cv},
\label{eq:total_loss}
\end{equation}
where $\lambda_{geo}=1.0$ and $\lambda_{cv}=0.1$.

\noindent\textbf{Material loss.}
We use the same material loss as MVInverse~\cite{wu2025mvinverse},
\begin{equation}
\mathcal{L}_{mat}
=
\sum_{Y\in\{A,R,M\}}
\left(
\mathcal{L}_{mse}^{Y}
+\mathcal{L}_{grad}^{Y}
\right)
+\mathcal{L}_{normal},
\label{eq:material_loss}
\end{equation}
where, $A$, $R$, and $M$ denote albedo, roughness, and metallicity, respectively.
Please refer to MVInverse for the detailed loss definitions.



\noindent\textbf{Geometry distillation loss.}
Following Pi3's geometric supervision scheme, we compute distillation losses between the material branch's auxiliary geometric predictions and the corresponding predictions from the original pretrained Pi3 network:
\begin{equation}
\begin{aligned}
\mathcal{L}_{geo}
={}&
\mathcal{L}_{depth}
+\lambda_{p}\mathcal{L}_{point}
+\lambda_{c}\mathcal{L}_{cam}\\
&+\lambda_{g}\mathcal{L}_{grad}
+\lambda_{cof}\mathcal{L}_{conf}.
\end{aligned}
\label{eq:geometry_distillation}
\end{equation}
where $\lambda_{p}=1.0$, $\lambda_{c}=1.0$,
$\lambda_{g}=0.1$, and $\lambda_{cof}=0.1$.
Detailed loss definitions are provided in the supplementary material.

\noindent\textbf{Cross-view warping loss.}
To constrain predictions of the same surface across viewpoints, we establish correspondences through reprojection at training time using ground-truth depth and calibrated cameras:
\begin{equation}
\mathcal{L}_{cv}
=
\frac{1}{3}\sum_{Y\in\{A,R,M\}}
\mathbb{E}_{(i,j)}
\left[
\left\|
\hat{Y}_i-\mathcal{W}_{j\rightarrow i}(\hat{Y}_j)
\right\|_{1,\mathrm{valid}}
\right].
\label{eq:cross_view_consistency}
\end{equation}
where $\hat{Y}_i$ denotes the predicted material map in view $i$, and $\mathcal{W}_{j\rightarrow i}$ reprojects predictions from view $j$ to view $i$. The norm $\|\cdot\|_{1,\mathrm{valid}}$ computes the mean absolute error over valid corresponding pixels and channels, excluding
occlusions and invalid correspondences. The expectation $\mathbb{E}_{(i,j)}$ averages over valid view pairs.

\section{Experiments}
\label{sec:experiments}


We test whether the two cues improve material estimation. On synthetic data, we measure the accuracy and cross-view consistency of albedo, roughness, and metallicity. On real images, we qualitatively compare material maps and evaluate relighting under known environment lighting. We ablate the training data, VLM guidance, the Pi3 branch, and subpatch cross-attention, and test robustness to incorrect class labels. We use Qwen 3.8 27B to assign coarse roughness and metallicity classes. The supplementary material includes additional comparisons, relighting videos, and user study results.


\subsection{Evaluation Metrics}
\label{sec:Metrics}

We evaluate material estimation on the held-out test sets of Hypersim~\cite{roberts2021hypersim}, Structured3D~\cite{zheng2020structured3d}, and InteriorVerse~\cite{InteriorVerse}. Using the ground-truth material maps as references, we report PSNR, SSIM, and LPIPS for albedo and RMSE for roughness and metallicity.

To assess material estimates on real data, where ground-truth material maps are unavailable, we evaluate relighting on the MIT Multi-Illumination dataset~\cite{MIT}. For each input image, we use the estimated geometry and materials to render the scene under a target HDR environment map recovered from a reflective metal sphere. We compute PSNR against the reference image captured from the input viewpoint under the target illumination.

\subsection{Baselines}
\label{sec:baseline}

We compare our method with representative material estimation methods under both single-view and multi-view settings, including RGB$\leftrightarrow$X~\cite{zeng2024rgbx}, Intrinsic Image Diffusion~\cite{kocsis2024intrinsic}, IDArb~\cite{li2025idarb}, DiffusionRenderer~\cite{liang2025diffusionrenderer}, SuperMat~\cite{hong2025supermat}, Ouroboros~\cite{sun2025ouroboros}, MAIR++~\cite{choi2025mairpp}, and MVInverse~\cite{wu2025mvinverse}. We evaluate these methods using their official pretrained
checkpoints. To assess the contribution of our training data, we additionally train MVInverse, IDArb, and MAIR++ on our dataset following their respective official initialization
schemes. All methods are evaluated on matched images from the held-out Hypersim~\cite{roberts2021hypersim}, Structured3D~\cite{zheng2020structured3d}, and InteriorVerse~\cite{InteriorVerse} test sets. Single-view evaluation uses one input image per test sample. For multi-view evaluation, we sample either three or five sparse input views from the same scene for each test sample, choosing the two view counts with equal probability.

\begin{figure}[t!]
    \centering
    \includegraphics[width=0.95\linewidth]{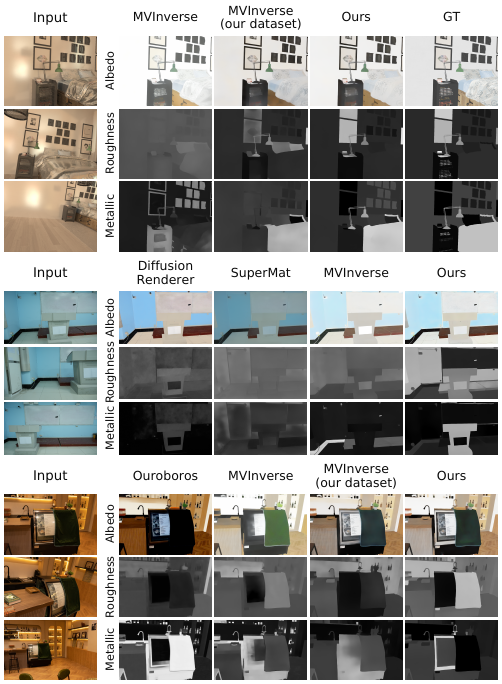}
    \caption{\textbf{Qualitative comparison of material decomposition on synthetic and real scenes. The third data is from SNISR \cite{wu2022snisr}.}}
    \label{fig:two_cases_materials_relighting}
\end{figure}

\subsection{Comparisons}
\label{sec:Comparisons}

\noindent\textbf{Synthetic data.} As shown in Table~\ref{tab:synthetic_real_comparison}, our method outperforms all baselines evaluated with their original checkpoints across all single-view and multi-view metrics. Retraining MVInverse, IDArb, and MAIR++ on our dataset improves their performance in both settings. In the multi-view setting, retraining increases MVInverse's albedo PSNR from 18.16 to 19.04~dB. Using the same training data, our method achieves an albedo PSNR of 21.41~dB and reduces the RMSE for roughness and metallicity to 0.1037 and 0.1042, respectively. These errors are {less than half} those of the best baseline with its original checkpoint and {a third lower} than those of MVInverse, the strongest retrained baseline. The first row of Fig.~\ref{fig:two_cases_materials_relighting} compares the predicted material maps on a synthetic scene. Additional qualitative comparisons are provided in the supplementary material.

\begin{table}[t]
\centering
\caption{Quantitative comparison of cross-view material consistency.
Evaluation is conducted on 15 scenes, with 5 scenes selected
from each of Hypersim, Structured3D, and InteriorVerse.}
\label{tab:cross_view_consistency}
\setlength{\tabcolsep}{4pt}
\renewcommand{\arraystretch}{1.12}
\resizebox{\columnwidth}{!}{%
\begin{tabular}{lccc}
\toprule
Method
& Albedo RMSE $\downarrow$
& Roughness RMSE $\downarrow$
& Metallic RMSE $\downarrow$ \\
\midrule

DiffusionRenderer~\cite{liang2025diffusionrenderer}
& 0.1101 & 0.0914 & 0.0325 \\

Ouroboros~\cite{sun2025ouroboros}
& 0.0823 & 0.0496 & 0.0785 \\

MVInverse~\cite{wu2025mvinverse}
& 0.0653 & 0.0481 & 0.0757 \\
\midrule
MVInverse (our dataset)
& 0.0556 & 0.0680 & 0.0513 \\

IDArb (our dataset)
& 0.0811 & 0.1271 & 0.0792 \\

MAIR++ (our dataset)
& 0.1186 & 0.0486 & N/A \\
\midrule
Ours (w/o  Pi3 branch)
& 0.0569 & 0.0547 & 0.0441\\
Ours (w/o $\mathcal{L}_{cv}$)
& 0.0472 & 0.0379 & 0.0290\\
\textbf{Ours}
& \textbf{0.0465} & \textbf{0.0350} & \textbf{0.0266} \\

\bottomrule
\end{tabular}%
}
\end{table}

\noindent\textbf{Cross-view consistency.}
On 15 scenes from Hypersim, Structured3D, and InteriorVerse, our method achieves the lowest cross-view RMSE for albedo, roughness, and metallicity, including when compared with retrained baselines (Table~\ref{tab:cross_view_consistency}). Retraining MVInverse lowers its roughness RMSE against ground truth from $0.2298$ to $0.1574$ (Table~\ref{tab:synthetic_real_comparison}) but raises its cross-view roughness RMSE from $0.0481$ to $0.0680$. We found that the original checkpoint yields a lower cross-view RMSE because its overly smooth predictions suppress local roughness variations. The frozen Pi3 branch provides consistent geometric features across views, and $\mathcal{L}_{cv}$ encourages agreement at corresponding surface points. Removing either increases cross-view RMSE for all three properties, with roughness RMSE rising to $0.0547$ without Pi3 and $0.0379$ without $\mathcal{L}_{cv}$. The supplementary material provides qualitative comparisons.

\begin{figure*}[t!]
    \centering
    \includegraphics[width=\linewidth]{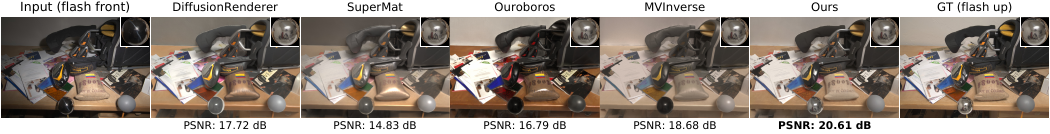}
    \caption{\textbf{Qualitative relighting comparison on a representative MIT test scene~\cite{MIT}.}}
    \label{fig:mit_relighting}
\end{figure*}

\noindent\textbf{Multi-Illumination test set.} We evaluate relighting on real scenes from the Multi-Illumination dataset~\cite{MIT} without training or fine-tuning on it. Our method achieves 17.92~dB PSNR, outperforming all baselines, including those retrained on our dataset (Table~\ref{tab:synthetic_real_comparison}). In Fig.~\ref{fig:mit_relighting}, we estimate materials from the front-flash image and relight the scene under upward-flash illumination using an HDR environment map recovered from the corresponding chrome-sphere observation. Our relighting result more closely reproduces the material appearance of the golf clubs and the appearance of the foreground spheres in the reference image. All methods share the same MoGe-3~\cite{Moge3} depth and normals and use identical Mitsuba~3~\cite{jakob2022mitsuba3} rendering settings. Further details are provided in the supplementary material.

\noindent\textbf{Real scenes.} We qualitatively evaluate the predicted material maps on real scenes in Fig.~\ref{fig:two_cases_materials_relighting}. In the second row, our method better recovers the roughness of the blackboard and the metallicity of the instructor's computer lectern. In the third row, our metallicity distinguishes the metal frame from the hanging towel and preserves fine details of the metal objects on the cabinet. Our roughness map also predicts higher roughness for the towel than for the adjacent panel.

\begin{table}[t]
\centering
\caption{Ablations on the synthetic test datasets.}
\label{tab:exp_ablation}
\footnotesize
\setlength{\tabcolsep}{2.5pt}
\renewcommand{\arraystretch}{1.12}
\begin{tabular}{lccccc}
\toprule

\multicolumn{1}{l}{\multirow{2}{*}{Variant}}
& \multicolumn{3}{c}{Albedo}
& \multicolumn{1}{c}{Roughness}
& \multicolumn{1}{c}{Metallic} \\

\cmidrule(lr){2-4}
\cmidrule(lr){5-5}
\cmidrule(lr){6-6}

& \multicolumn{1}{c}{PSNR $\uparrow$}
& \multicolumn{1}{c}{SSIM $\uparrow$}
& \multicolumn{1}{c}{LPIPS $\downarrow$}
& \multicolumn{1}{c}{RMSE $\downarrow$}
& \multicolumn{1}{c}{RMSE $\downarrow$} \\

\midrule

w/o VLM guidance
& 21.09 & 0.8265 & 0.2129 & 0.1397 & 0.1408 \\

w/o Pi3 branch
& 20.40 & 0.8193 & 0.2277 & 0.1169 & 0.1182 \\

w/o subpatch
& 21.21 & 0.8280 & 0.2112 & 0.1047 & 0.1060 \\

w/o $\mathcal{L}_{cv}$
& 21.27 &0.8297 & 0.2072 & 0.1063 & 0.1047 \\

\textbf{full}
& \textbf{21.41} & \textbf{0.8311} & \textbf{0.2036}
& \textbf{0.1037} & \textbf{0.1042} \\

\bottomrule
\end{tabular}
\end{table}

\subsection{Ablations}
\label{sec:ablations}

We ablate VLM guidance, the Pi3 branch, subpatch cross-attention, and the cross-view consistency loss $\mathcal{L}_{cv}$ on the synthetic test sets (Table~\ref{tab:exp_ablation}). The full model performs best across all reported metrics. Removing VLM guidance increases roughness and metallicity RMSE from 0.1037 and 0.1042 to 0.1397 and 0.1408, respectively, supporting the use of coarse per-object classes. Removing the Pi3 branch lowers albedo PSNR from 21.41 to 20.40~dB and raises roughness and metallicity RMSE to 0.1169 and 0.1182. The branch also provides geometric cues that promote cross-view consistency. Subpatch cross-attention helps resolve fine material details, lowering albedo LPIPS from 0.2112 to 0.2036 and slightly reducing roughness and metallicity RMSE. Removing $\mathcal{L}_{cv}$ lowers albedo PSNR by 0.14~dB and raises roughness and metallicity RMSE to 0.1063 and 0.1047. The supplementary material illustrates the effects of the Pi3 branch on cross-view consistency and of subpatch cross-attention on local material detail.

\subsection{VLM Guidance and Robustness to VLM Errors}
\label{sec:discussion}

The VLM's classes draw on recognition, the cue motivating our approach (\cref{sec:intro}). When asked to grade roughness and metallicity, it {often identifies the likely material in its reasoning before assigning classes}, and answers \emph{unknown} when the visual evidence is insufficient.

\begin{figure}[t]
  \centering
  \includegraphics[width=0.9\columnwidth]{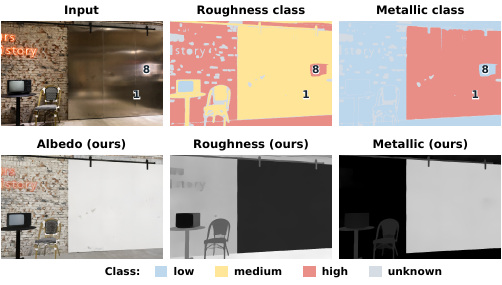}
  \caption{\textbf{Robustness to VLM errors.} In this single view, the VLM assigns medium roughness and high metallicity to a metal panel (segment~1) but wrongly assigns high roughness and low metallicity to a bright reflection on the same panel (segment~8). Our predictions {remain consistent across the whole panel}.}
  \label{fig:Discussion}
\end{figure}

These classes are imperfect. Across our synthetic test sets, the VLM assigns the wrong roughness class to 10.38\% of segments and the wrong metallicity class to 8.34\%. SAM2 can also split a single surface into several segments that receive different classes. Because the classes condition the network rather than fix its output, image evidence can override a wrong class. In the single-view example in \Cref{fig:Discussion}, our method corrects the VLM's misclassification of the bright reflection, predicting it as part of the same smooth metallic surface as the rest of the panel. We also observe that {additional views of the same surface can help correct wrong classes in individual views}; we provide qualitative multi-view comparisons in the supplementary material.

\section{Conclusion}
Roughness and metallicity are hard to estimate wherever reflections are weak, because the image alone does not constrain them. We have shown that two cues humans use, recognizing what a surface is made of and seeing how its reflections change across views, can be combined in a single feed-forward network. Per-object classes from a VLM are too coarse to use as answers, yet as conditioning they {reduce roughness and metallicity error by about a quarter}, and a frozen geometric foundation model {supplies cross-view correspondence} without being degraded by material training. More broadly, our results suggest that the recognition knowledge of general-purpose VLMs can enter dense physical estimation as weak guidance that a network is free to refine, without being trusted as labels.

\noindent\textbf{Limitations.}
Our guidance inherits the errors of the VLM: although the network {partly overrides wrong classes} (\cref{sec:discussion}), it {does not fully recover from them}.  Our framework {can also misattribute radiance from visible light sources and other self-emissive surfaces to reflection}, reducing accuracy in emissive regions, and {its single-layer Cook--Torrance BRDF} cannot represent layered materials such as clear-coated paint, whose reflectance depends on both the base layer and the clear coat. Modeling emission explicitly and adopting layered BRDFs would address both.


\section*{LLM Usage Statement}

From our own ideas, OpenAI ChatGPT and Anthropic Claude were used to assist with paper structure and language creation and editing.
The authors reviewed and verified the
scientific content, mathematical formulations,
references, and experimental results.


{
    \small
    \bibliographystyle{ieeenat_fullname}
    \bibliography{main}
}


\end{document}